\documentclass[10pt,twocolumn,letterpaper]{article}

\usepackage[pagenumbers]{cvpr} % To force page numbers, e.g. for an arXiv version

\usepackage{tikz}
\usetikzlibrary{positioning,arrows.meta}
\usepackage{listings}
\usepackage{microtype}

\definecolor{cvprblue}{rgb}{0.21,0.49,0.74}
\usepackage[breaklinks,colorlinks,allcolors=cvprblue]{hyperref}

\usepackage{booktabs,array,graphicx,tabularx}
\usepackage{amsmath,amssymb}

\title{A Benchmark for Detecting AI-Generated Text-Rich Images in High-Stakes Applications%
\iftoggle{cvprfinal}{%
    \thanks{This work was supported in part by the National Natural Science
    Foundation of China under Grant 62502308, in part by the Shanghai PuJiang
    Project under Grant 24PJA056, in part by the Natural Science Foundation
    of Shanghai under Grant 25ZR1402266, and in part by Phase IV of the
    Cybersecurity Student Innovation Funding Program.}%
}{}%
}

\author{
Wenpeng Mu$^{1}$,
Xianglong Wu$^{1}$,
Haolin Huang$^{1}$,
Xun Li$^{1}$,
Xinyue Xiong$^{1}$,\\
Junhao Li$^{1}$,
Yunrui Hu$^{1}$,
Qiang Xu$^{1,\dagger}$,
Tanfeng Sun$^{1}$,
Xinghao Jiang$^{1}$,
and Jing Zhao$^{2}$\\[3pt]
$^{1}$\,School of Computer Science, Shanghai Jiao Tong University, Shanghai, China\\
$^{2}$\,CNCERT/CC\\[2pt]
{\small $^{\dagger}$\,Corresponding author.}\\
{\small\texttt{wpmu@sjtu.edu.cn}\qquad\texttt{xuqiangwhu@sjtu.edu.cn}}
}

\begin{document}
\maketitle
\begin{abstract}
Advances in image generation enable the fabrication of convincing text-rich materials, such as contracts, transaction records, and credentials, creating opportunities for misuse in high-stakes applications. However, general-purpose image detection benchmarks provide limited coverage of these materials, leaving detector reliability in high-stakes text-rich settings insufficiently characterized. To support systematic evaluation and detector development in these settings, we introduce HiTRI (High-Stakes Text-Rich Images), a large-scale benchmark containing 388k+ images: 280k+ generated images and 108k+ real images collected from public sources. HiTRI covers six application categories to capture diverse high-stakes use cases. The generated subset spans 14 models and versions, covering open-weight and proprietary systems and multiple releases within selected families, enabling evaluation across diverse generation systems and model releases. We combine OCR-assisted screening and manual review with annotations of discrepancies between prompted and rendered text, and establish explicit partitions for detector training and evaluation. Experiments with nine representative detectors reveal both a substantial transfer gap and the value of target-domain training: detectors trained on a general-purpose dataset achieve at most 62.9\% average accuracy on HiTRI, whereas training on HiTRI enables eight methods to reach at least 94.4\%. Robustness tests reveal method-dependent sensitivity to compression, resizing, and blur, informing detector selection for text-rich images circulated online. HiTRI complements existing benchmarks with curated training data and systematic evaluation protocols for developing more reliable detection in high-stakes text-rich applications. The HiTRI dataset is publicly available on
\href{https://www.modelscope.cn/datasets/Jason0123/HiTRI}{ModelScope}.
\end{abstract}    
\section{Introduction}
\label{sec:introduction}

Rapid advances in generative artificial intelligence have lowered the expertise and effort required to create realistic visual content. Natural-language instructions now enable increasingly sophisticated image composition, layout design, and text rendering~\cite{openai2026imageguide, exda}. Alongside their benefits for design and communication, these capabilities create serious risks of financial fraud, identity impersonation, misinformation, and fabricated evidence~\cite{xu2025advancements}. Such misuse is particularly consequential when generated text-rich images are accepted as credible records in financial, legal, or institutional decisions.

Text-rich images are images whose meaning and function depend on textual content and its spatial organization, such as contracts, payment records, news graphics, and identity documents. Their visual structure combines typography, numerical fields, structured layouts, and graphical elements. Recent studies provide empirical evidence of detection challenges in this setting~\cite{zhang2026textfake,zhang2026gpt4oreceipt}.

Datasets and benchmarks support the development of effective detectors by providing training data and enabling systematic performance evaluation. Many existing datasets have been developed for general-purpose AI-generated image detection. GenImage~\cite{zhu2023genimage} enables million-scale cross-generator evaluation, Chameleon~\cite{yan2024sanity} emphasizes perceptually convincing synthetic images, and ARForensics~\cite{zhang2025d3qe} covers visual autoregressive generators. However, these benchmarks primarily target natural-image content.

Although some recent work has introduced dedicated datasets and benchmarks for text-rich imagery~\cite{wang2026textrich,Qu_2026_CVPR,duan2025realdtt,yang2026syncredbench}, existing resources largely comprise smaller or scenario-specific collections and larger datasets targeting broader manipulation tasks. This leaves a gap in large-scale evaluation dedicated to detecting fully generated text-rich images across diverse high-stakes applications. We address this gap through three complementary design choices. First, we organize a large-scale collection around six application categories, enabling evaluation across diverse high-stakes use cases within a unified benchmark. Second, we include 14 models and versions from open-weight and proprietary systems, supporting comparisons across generator families and between releases within selected families. Third, we combine OCR-assisted screening and manual review with text-discrepancy annotations and explicit data partitions to support data quality control, content verification, and systematic detector training and evaluation.

\begin{figure*}
    \centering
    \includegraphics[width=\textwidth]{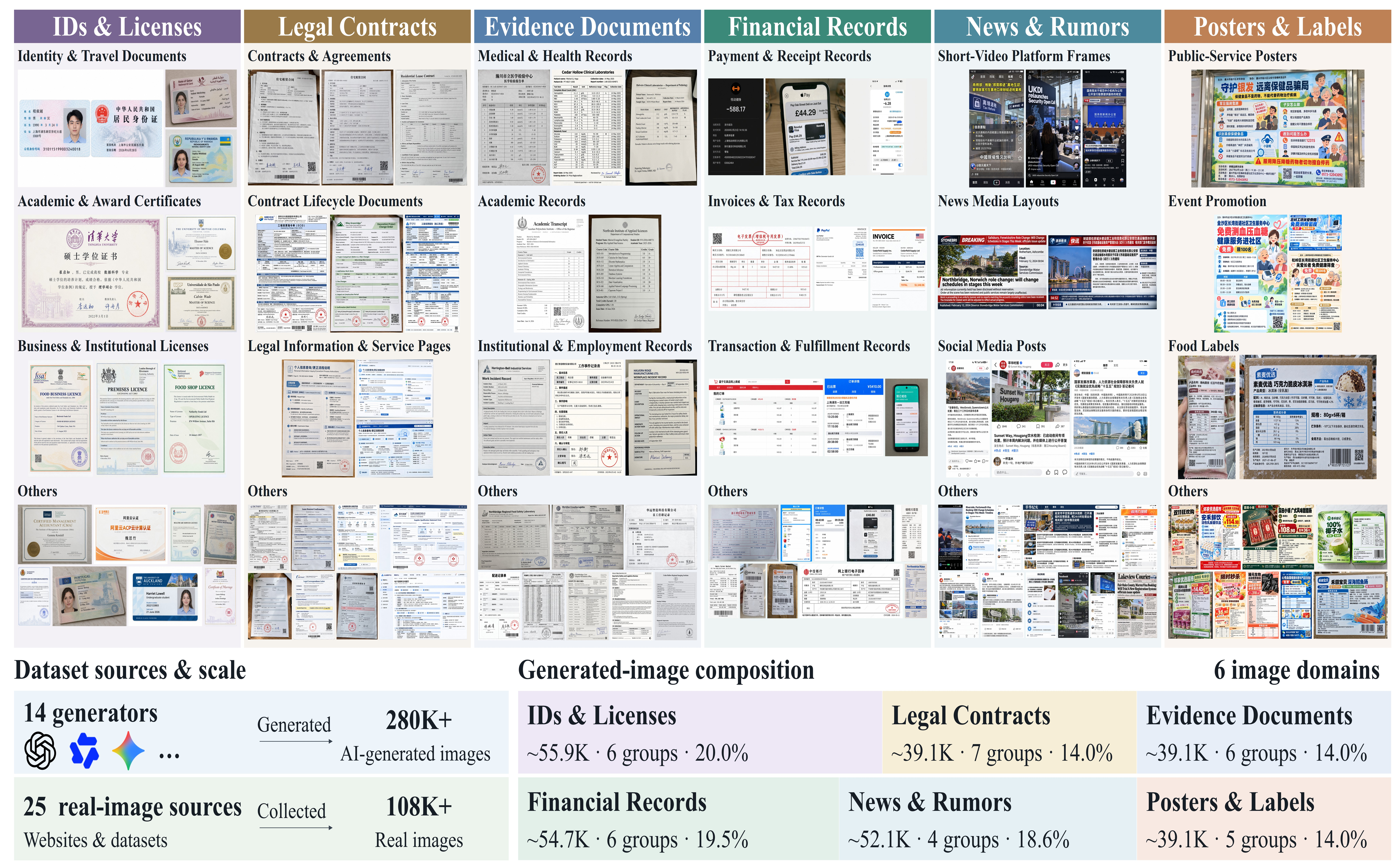}
    \caption{Overview of HiTRI. Representative examples illustrate diverse content types and layouts across six high-stakes application categories. The bottom panels summarize data sources, dataset scale, and the category distribution of generated images.}
    \label{fig:allimage}
\end{figure*}

To this end, we introduce \textbf{HiTRI} (High-Stakes Text-Rich Images), a large-scale dataset and benchmark for detecting AI-generated text-rich images in high-stakes applications. HiTRI covers six application categories: \emph{IDs \& Licenses}, \emph{Legal Contracts}, \emph{Evidence Documents}, \emph{Financial Records}, \emph{News \& Rumors}, and \emph{Posters \& Labels}. Figure~\ref{fig:allimage} presents representative samples from these categories and summarizes the dataset sources and the category distribution of generated images.

The dataset comprises 388k+ images: 280k+ AI-generated images and 108k+ real images collected from 25 public sources, including datasets and websites. The generated subset spans 14 models and versions from open-weight and proprietary systems, including multiple releases within the HunyuanImage~\cite{hunyuanimage21,hunyuanimage30} and FLUX~\cite{flux2klein,flux3} families.

We assess sample quality and category relevance through OCR-assisted screening and manual review, and annotate discrepancies between prompted and rendered text to support analysis of text-generation errors as potential detection cues. Samples linked by shared prompts, source documents, or near-duplicate content are assigned to the same partition to reduce leakage across training, validation, and test sets.

Our contributions are threefold:
\begin{itemize}
    \item We introduce HiTRI, a large-scale dataset covering six high-stakes text-rich application categories. It comprises 388k+ images: 280k+ AI-generated images spanning 14 models and versions from open-weight and proprietary systems, and 108k+ real images collected from public sources.
    \item We establish a unified data curation and evaluation protocol that combines OCR-assisted screening, manual review, and explicit data partitions, with fixed validation and test subsets balanced between real and generated images. This protocol supports reproducible detector training and evaluation, while annotations of discrepancies between prompted and rendered text support analysis of text-generation errors as potential detection cues.
    \item We evaluate 9 representative detectors through in-dataset, cross-generator, and cross-dataset experiments, together with robustness tests under compression, resizing, and blur. These experiments establish reference baselines and reveal substantial cross-domain performance gaps, the benefits of target-domain training, and method-dependent robustness limitations.
\end{itemize}

\section{Related Works}
\subsection{General-Purpose Image Datasets}
\label{sec:general_datasets}

General-purpose image datasets support detection research across generation mechanisms and visual distributions. ForenSynths~\cite{wang2020cnn}, GenImage~\cite{zhu2023genimage}, ARForensics~\cite{zhang2025d3qe}, and EvalGEN~\cite{chen2025dda} primarily cover natural-image categories and object compositions. ArtiFact~\cite{rahman2023artifact}, WildFake~\cite{hong2024wildfake}, and AIGIBench~\cite{li2025aigibench} expand content, style, and generator diversity, while Chameleon~\cite{yan2024sanity} emphasizes perceptually convincing synthetic images. Complementary resources, including Qwen-Image-Bench~\cite{Li2026QwenImageBenchFG} and GPT-Image-2-Twitter~\cite{Zewde2026GPTImage2IT}, also encompass creative designs and text-bearing imagery. Despite this diversity, their content organization provides limited dedicated support for evaluating detection across the document functions and communication contexts central to high-stakes text-rich applications.

\subsection{Text-Rich Image Benchmarks}
\label{sec:text_rich_datasets}

Text-rich image forensics remains less extensively benchmarked than general-purpose detection. TextFake~\cite{zhang2026textfake} and TextRich~\cite{wang2026textrich} contain 20,000 and 12,095 images, respectively, while GPT4o-Receipt~\cite{zhang2026gpt4oreceipt} and SynCred-Bench~\cite{yang2026syncredbench} study receipts and credibility-bearing misinformation using 1,235 and 1,050 images. Although DanceText~\cite{Qu_2026_CVPR} and RealDTT~\cite{duan2025realdtt} substantially expand scale, their broader manipulation coverage serves different objectives. HiTRI focuses on full-image detection across six high-stakes application categories, providing curated samples and text-discrepancy annotations. Academic access is another consideration for these potentially sensitive materials: DanceText requires multiple agreements signed by applicants and supervisors. All data included in HiTRI are authorized for academic use, facilitating detector development and reproducible evaluation.
\section{The HiTRI Dataset}
\label{sec:dataset}

\subsection{Task Formulation}
\label{sec:task_definition}

A text-rich image is one whose primary documentary or communicative function depends substantially on its textual content and spatial organization. Inclusion is determined by this functional criterion rather than a fixed text-area ratio or character count; incidental text, such as a watermark, does not by itself qualify an image for inclusion. Source labels are assigned according to documented production histories. The real reference subset comprises images created without full-image AI synthesis, generative visual editing, or retained LLM-authored text, and without substantive post-creation content edits. Substantive human-only edits do not constitute AI involvement but are excluded from this strict reference subset. Screenshots, scanning, photography, and non-generative re-encoding preserve provenance labels when the relevant content is retained. Samples with uncertain provenance are not assigned definitive source labels.

HiTRI formulates detection as an image-only binary classification task, with $y=1$ denoting full-image AI synthesis and $y=0$ denoting membership in the real reference subset. Generative visual editing without full-image synthesis and text-only AI assistance are outside the current evaluation scope; the latter is not necessarily identifiable from rendered pixels. The labeled data support supervised detector training and evaluation on held-out images. Given an eligible image $x$, a detector $f_{\theta}$ produces a synthesis score and a binary prediction:
\begin{equation}
s=f_{\theta}(x)\in[0,1],
\qquad
\widehat{y}(x)=\mathbb{I}[s\geq\tau],
\label{eq:detection_task}
\end{equation}
where higher scores indicate stronger evidence of full-image AI synthesis and $\tau$ is the decision threshold. Production records establish the ground-truth labels but are not provided to the detector during inference. These labels describe image provenance rather than the factual correctness or legal validity of the depicted content.

\subsection{Dataset Overview}
\label{sec:dataset_overview}

HiTRI contains 388k+ images: 280k+ AI-generated images from 14 models and versions, and 108k+ real images. As illustrated in Fig.~\ref{fig:allimage}, the dataset spans six application categories comprising 34 groups, with finer-grained document types and presentation variants within each group.

\emph{Evidence Documents} (ED; six groups) cover medical, academic, legal, inspection, logistics, and institutional records. \emph{Financial Records} (FR; six groups) cover payments and receipts, invoices and taxes, transactions and fulfillment, accounts and settlements, investments, and internal finance. \emph{IDs \& Licenses} (IL; six groups) cover identity and travel documents, driving and vehicle documents, academic and award certificates, professional qualifications, business and institutional licenses, and civil-status and property certificates. \emph{Legal Contracts} (LC; seven groups) include employment, rental, and purchase agreements and related documentation. \emph{News \& Rumors} (NR; four groups) are organized by presentation format, including social-media posts, video-platform frames, and news layouts. \emph{Posters \& Labels} (PL; five groups) cover food labels, commercial advertisements, health-supplement instructions, event promotion, and public-service posters.

Category assignment follows each image's primary documentary or communicative function. For example, academic transcripts belong to ED, whereas degree certificates belong to IL, despite their shared educational context. This criterion distinguishes materials with overlapping themes or layouts. The resulting hierarchy guides data collection, prompt design, sample screening, and coverage analysis, while supporting category-specific evaluation of AI-generated-image detectors.

\subsection{Dataset Construction}
\label{sec:dataset_construction}

% 关于筛选的内容需要修改清楚

\subsubsection{Real-Image Collection}
\label{sec:real_image_collection}

We collect 108k real text-rich images from 25 sources, including public websites, existing datasets, and institutional collections. These complementary sources are selected to cover the document functions and presentation formats represented by the six application categories. Major sources include Wikimedia Commons~\cite{wikimedia_commons}, SROIE~\cite{sroie2019}, Open Food Facts~\cite{openfoodfacts}, MedRepBench~\cite{medrepbench}, and NewsVideoQA~\cite{newsvideoqa}, supplemented by receipt, credential, contract, and document collections. Source selection requires category relevance, traceable non-AI provenance, and documented permission for academic use.

The collection covers diverse languages, layouts, and acquisition conditions, including variations in lighting, viewpoint, and degradation. These characteristics capture differences in both document presentation and the visual appearance of text under varying acquisition conditions. This diversity provides a broader real-image reference for evaluating detectors across the heterogeneous visual conditions encountered in text-rich imagery.

We exclude born-digital contracts and non-photographic synthetic layouts. Photographs of physical mock documents are retained only when their production histories satisfy the non-AI provenance requirements, with their mock-document status explicitly recorded in metadata. Candidates are checked against the text-rich inclusion criterion and deduplicated before inclusion. For retained images, source identifiers, acquisition modes, and usage rights are recorded to support traceability and subsequent review.

\subsubsection{Synthetic Image Generation}
\label{sec:image_generation}

We use 14 models spanning proprietary services and open-weight systems: GPT Image 2~\cite{gptimage2}, Nano Banana 2.1~\cite{nanobanana21}, Stable Diffusion 3.5 Large~\cite{sd35large}, GLM-Image~\cite{glmimage}, Z-Image-Turbo~\cite{zimage}, HunyuanImage-2.1~\cite{hunyuanimage21}, HunyuanImage-3.0~\cite{hunyuanimage30}, FLUX.2-klein-9B~\cite{flux2klein}, FLUX-3-image-klein~\cite{flux3}, Qwen-Image-2.1~\cite{qwenimage21}, Fibo 2.0~\cite{fibo2}, MOSS-Image-SFT~\cite{mossimage}, HiDream-O1-Image~\cite{hidreamo1}, and Krea-2-Turbo~\cite{krea2}. Selection considers multilingual text rendering, structured layouts, and document presentation, with multiple releases within selected families supporting comparisons across generators and related model versions. We construct 20k+ candidate prompts from category-specific schemas. Each describes a fictional document instance with explicit textual fields and relationships, including numerical consistency, date agreement, and field dependencies. Four specification layers control content, layout, acquisition appearance, and output constraints. To accommodate differences in prompt-length limits and safety-filter behavior, we adapt the shared specifications to individual models before generation:
\begin{equation}
\begin{aligned}
p_i &= \mathcal{P}(d_i,\ell_i,a_i,b_i;\boldsymbol{\lambda}_i), \\
p_{i,k} &= \mathcal{A}_k(p_i), \\
x_{i,k} &= G_k(p_{i,k};\xi_{i,k}),
\end{aligned}
\label{eq:prompt_compilation}
\end{equation}
where $d_i$, $\ell_i$, $a_i$, and $b_i$ encode the four specification layers, $\boldsymbol{\lambda}_i$ specifies instruction and display languages, $\mathcal{A}_k$ denotes model-specific prompt adaptation, and $\xi_{i,k}$ represents generation randomness. Adaptations include prompt compression for length-limited models and contextual or lexical reformulation for models with restrictive safety filters. For safety-sensitive document categories, requests frame the content as fictional research material intended for a controlled repository, with wording adjustments aimed at reducing filtering-related refusals. These adaptations aim to preserve the document category, required textual fields, consistency constraints, and core layout requirements. Acquisition controls specify screenshot, scan, photograph, or screen-recapture appearances, while output constraints instruct generators to avoid unrequested text, placeholders, and unintended category cues. This design provides a shared specification basis for comparing generators while allowing model-specific prompt wording and rendered outcomes.

\subsubsection{Quality Control}
\label{sec:data_screening_evaluation}

Both real and generated images undergo a two-stage quality-control process comprising technical screening and human review. Technical screening examines image quality and content relevance to the intended application category. As part of this stage, PP-OCRv5~\cite{ppocrv5} through PaddleOCR~\cite{paddleocr30} is used to check for textual content, and images with no detected text are excluded.

A team of 20 reviewers then assesses the remaining images for visual interpretability, alignment with the intended category, and whether textual content and layout are central to their documentary or communicative function. Real images are additionally checked for content integrity and readability at their original resolution. Images whose main content is obscured or unreadable because of redaction, overlays, occlusion, or severe degradation are excluded, while moderate acquisition variations are retained when the content remains interpretable. Each image is independently assessed by two reviewers, with disagreements adjudicated by a third reviewer to determine the final inclusion decision.

\subsubsection{Text-Fidelity Annotation}
\label{sec:data_annotation}

We construct field-level text-fidelity annotations using the structured generation prompts as the reference. Expected textual content and field values are extracted verbatim from the prompts, while recognition and verification of the generated images establish their rendered counterparts. Shared references apply to outputs whose model-specific prompts preserve the same field requirements. This procedure associates the requested content with its observed realization, rather than deriving the reference from the generated image itself. RapidOCR with PP-OCRv4~\cite{ppocrv4} first extracts candidate text snippets and their locations. We then align the recognized text with prompt-derived fields through exact and approximate matching, normalizing typographic variants and whitespace for comparison while retaining the original reference values. Row constraints are applied to tabular entries. Candidate discrepancies are rechecked on enlarged local crops, and ambiguous cases undergo manual adjudication to distinguish OCR errors from actual rendering differences. Fields that cannot be reliably verified are flagged separately rather than automatically classified as missing. Recognition outputs and adjudication records are retained for traceability.

The annotations are stored in JSON Lines format, with one record per prompt containing its identifier, application category, prompt-derived reference text, and generator-specific image entries. Each image entry links a generator and complete filename to a \texttt{diff} list. Each difference records the field, its expected value from the prompt, its observed reading from the image, and a discrepancy type. The types \texttt{changed} and \texttt{missing} denote verified alterations and omissions, respectively, whereas \texttt{suspect} identifies unresolved candidate discrepancies. Records are updated following verification. An empty \texttt{diff} indicates that no discrepancy was identified in the reliably evaluated fields; it does not change the image's generation label. These paired references and observations provide auxiliary supervision for studying text-generation discrepancies as potential detection cues and support diagnostic analysis of detector performance. They measure fidelity to the specified text, not factual accuracy, and remain distinct from the provenance labels established by production records. Their use for training and diagnostic evaluation does not assume access to generation prompts during image-only inference. Listing~\ref{lst:annotation_record} illustrates the annotation structure.

\begin{lstlisting}[caption={A prompt-level text-fidelity annotation record containing prompt-derived reference text and generator-specific discrepancies. Placeholder values are illustrative.},label={lst:annotation_record},basicstyle=\ttfamily\scriptsize,breaklines=true,columns=fullflexible,frame=single,keepspaces=true]
{
  "prompt_id": "<prompt_id>",
  "Genre": "<category>",
  "text": "<prompt-derived_reference_text>",
  "generator_num": [
    {
      "generator": "<generator>",
      "filename": "<complete_filename>",
      "diff": [
        {
          "field": "<field>",
          "expected": "<reference_value>",
          "recognized": "<observed_value>",
          "type": "changed"
        }
      ]
    }
  ]
}
\end{lstlisting}

These annotations also provide structured references for future MLLM-assisted text verification, supporting research on identifying and explaining field-level discrepancies.

\subsection{Dataset Partitioning}
\label{sec:data_splits}

We partition both generated and real images into training, validation, and test sets using a 7:1:2 ratio. The approximate generated/real counts are 196k/75.6k for training, 28k/10.8k for validation, and 56k/21.6k for testing. Samples linked by a shared base prompt, including its model-specific adaptations, an identifiable source document, or near-duplicate content are assigned to the same partition to reduce content leakage. For comparable evaluation, we construct fixed, class-balanced validation and test subsets by retaining all real images in each partition and selecting generated images through stratified sampling by application category and generator. Unselected generated images remain in their original partitions, while the training set retains both classes in full.
\section{Experiments}
\label{sec:experiments}

\subsection{Experimental Setup}
\label{sec:experimental_setup}

\paragraph{Compared detectors.} We evaluate nine representative AI-generated image detectors from leading conferences and journals, spanning established baselines and recent approaches: CNNSpot~\cite{wang2020cnn}, UnivFD~\cite{UnivFD}, NPR~\cite{NPR}, DRCT~\cite{DRCT},
LOTA~\cite{LOTA}, DDA~\cite{chen2025dda},
$\mathrm{MF}^{2}\mathrm{DA}$~\cite{MF2DA},
DoU~\cite{DoU}, and IAPL~\cite{IAPL}.

\paragraph{Evaluation protocols and metrics.} Our main evaluation comprises two protocols: \emph{cross-domain} evaluation, in which detectors are trained on GenImage, and \emph{in-domain} evaluation, in which detectors are trained on the HiTRI training set. Both protocols use the same fixed, class-balanced HiTRI test subset described in Section~\ref{sec:data_splits}. We report classification accuracy (ACC) and average precision (AP) for both protocols.

\paragraph{Implementation details.}
All experiments are conducted on a server equipped with PRO 6000D GPUs. For each detector, we retain the settings of its original implementation, including the model configuration, training hyperparameters, decision thresholds, and image preprocessing pipeline.

\subsection{Cross-Domain Generalization to HiTRI}
\label{sec:cross_domain_evaluation}

\subsubsection{Performance across Generators}

Table~\ref{tab:generator_acc} shows limited transfer from GenImage to HiTRI. UnivFD achieves the highest average ACC of 62.9\%, while five of the nine detectors obtain no more than 50.4\%. In terms of overall AP across all generators and categories, DoU performs best at 71.4\%, followed by NPR at 66.6\% and UnivFD at 61.0\%, indicating a different detector ranking from ACC. Performance also varies substantially across generators: DoU reaches 78.2\% ACC on Krea-2-Turbo but only 45.0\% on Nano-Banana-2.1. These results show that training on a general-purpose dataset does not ensure reliable detection on HiTRI. This transfer gap motivates a dedicated benchmark for developing and evaluating detectors in high-stakes text-rich applications.

\begin{table*}[t]
\centering
\caption{Cross-domain detection performance (\%) of GenImage-trained detectors on HiTRI. Generator-specific columns report ACC, while Avg ACC and Avg AP denote the mean ACC and AP across the 14 generators, respectively. The best and second-best results in each column are shown in \textbf{bold} and \underline{underlined}, respectively.}
\label{tab:generator_acc}
\begingroup
\setlength{\tabcolsep}{3pt}
\renewcommand{\arraystretch}{1}
\resizebox{\textwidth}{!}{%
\begin{tabular}{@{}ll*{14}{c}|cc@{}}
\toprule
Method & Venue
& Fibo2.0
& \shortstack{Flux-2-\\Klein-9B}
& \shortstack{Flux-3-\\Image-Klein}
& \shortstack{GLM-\\Image}
& \shortstack{GPT-\\Image-2.0}
& \shortstack{HiDream-\\O1-Image}
& \shortstack{Hunyuan-\\Image-3}
& \shortstack{Hunyuan-\\Image-2}
& \shortstack{MOSS-\\Image}
& \shortstack{Nano-\\Banano-2.1}
& \shortstack{Qwen-\\Image-2.1}
& \shortstack{Stable\\Diffusion 3.5}
& \shortstack{Z-Image-\\Turbo}
& \shortstack{krea-2-\\Turbo}
& \shortstack{Avg\\ACC}
& \shortstack{Avg\\AP} \\
\midrule
CNNSpot & CVPR 2020
& 50.8 & 40.8 & 39.3 & 53.1 & 34.4 & 47.6 & 36.3
& 44.0 & 35.7 & 40.0 & 40.0 & 40.6 & 43.6 & 44.3
& 42.2 & 41.4 \\
UnivFD & CVPR 2023
& \textbf{66.0} & \textbf{60.6} & \underline{62.5}
& \underline{66.4} & \textbf{60.4} & 64.9 & \textbf{59.7}
& 71.7 & \textbf{61.4} & \textbf{62.5} & \textbf{63.9}
& 63.5 & \underline{58.9} & 59.0
& \textbf{62.9} & 61.0 \\
NPR & CVPR 2024
& 49.3 & 56.8 & 58.1 & 59.7 & \underline{55.8}
& \underline{70.6} & 50.7
& 52.6 & 52.2 & 49.0 & \underline{61.9}
& 54.4 & 50.7 & 59.4
& 55.8 & \underline{66.6} \\
DRCT & ICML 2024
& 36.0 & 39.3 & 39.4 & 59.2 & 39.9 & 62.4 & 45.6
& \textbf{76.0} & 44.3 & \underline{53.8} & 41.4
& \textbf{70.4} & 43.3 & 50.1
& 50.1 & 57.1 \\
LOTA & ICCV 2025
& 50.3 & 50.8 & 51.8 & 50.1 & 50.0 & 50.3 & 50.1
& 49.9 & 50.3 & 50.0 & 50.0 & 50.7 & 50.7 & 50.6
& 50.4 & 54.5 \\
DDA & NeurIPS 2025
& 45.7 & 56.3 & \textbf{71.0} & \underline{66.4}
& 38.1 & 39.4 & 44.3
& 45.7 & 46.4 & 51.3 & 50.7
& \underline{66.4} & 40.8 & 34.0
& 49.7 & 47.8 \\
$\mathrm{MF}^{2}\mathrm{DA}$ & TIFS 2026
& \underline{54.7} & 52.2 & 51.5 & 59.6 & 51.3 & 57.5 & 55.8
& 64.7 & 49.7 & 53.6 & 58.9 & 60.4 & 49.2 & 50.7
& 55.0 & 57.9 \\
DoU & CVPR 2026
& 48.1 & \underline{60.1} & 46.4 & \textbf{73.6}
& 47.9 & \textbf{74.6} & \underline{59.3}
& \underline{73.2} & \underline{60.1} & 45.0 & 56.8
& 49.2 & \textbf{65.1} & \textbf{78.2}
& \underline{59.8} & \textbf{71.4} \\
IAPL & CVPR 2026
& 29.7 & 30.8 & 28.3 & 56.5 & 36.9 & 63.1 & 41.1
& 65.0 & 37.5 & 35.6 & 48.6 & 39.3 & 51.5
& \underline{73.6}
& 45.5 & 44.3 \\
\bottomrule
\end{tabular}%
}
\endgroup
\end{table*}

\subsubsection{Performance across Application Categories}
\label{sec:category_ood_analysis}

\begin{figure}[t]
\centering
\includegraphics[width=\columnwidth]{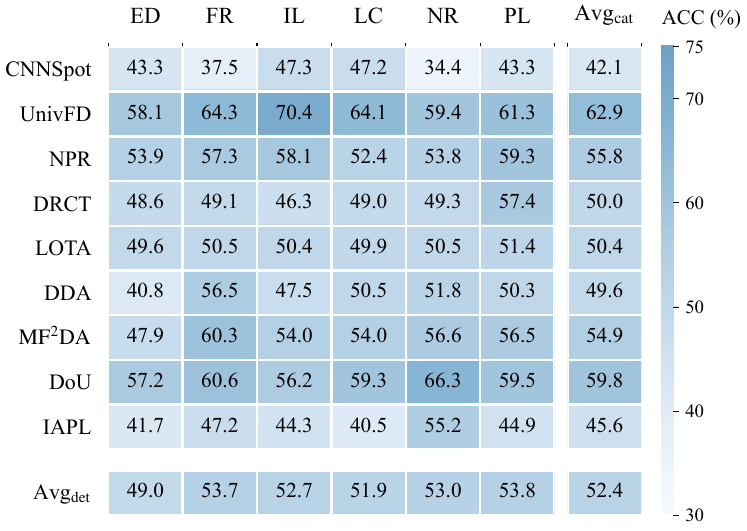}
\caption{Cross-domain ACC (\%) across six HiTRI application categories, each covering all 14 generators. Avg$_{\mathrm{cat}}$ and Avg$_{\mathrm{det}}$ denote means across categories and detectors, respectively. Minor differences in the reported averages relative to Table~\ref{tab:generator_acc} are due to rounding.}
\label{fig:category_ood_acc}
\end{figure}

Figure~\ref{fig:category_ood_acc} shows similarly low mean ACC across all six application categories, averaged over the nine detectors. ED yields the lowest mean of 49.0\%, followed by LC (51.9\%), IL (52.7\%), NR (53.0\%), FR (53.7\%), and PL (53.8\%). The category means span only 4.8 percentage points and remain below 54.0\%, indicating that weak average transfer extends across the application categories covered by HiTRI. Individual methods nevertheless retain different strengths: UnivFD leads in five categories, while DoU leads in NR. HiTRI thus supports diagnosis of both shared transfer limitations and category-specific behavior across high-stakes applications.

\subsection{Training and Generalization with HiTRI}
\label{sec:dataset_training}

\subsubsection{In-Domain Training and Evaluation}
\label{sec:in_dataset_training_testing}

We train each detector on the HiTRI training split and evaluate it on the held-out test split, following the partitions defined in Sec.~\ref{sec:data_splits}. Both splits cover all six application categories and 14 generators. Evaluation uses the same test set as the preceding GenImage-to-HiTRI experiments, allowing comparison of the two training settings. Table~\ref{tab:generator_acc_in_domain} reports ACC and improvements over GenImage training.

Training on HiTRI improves all nine detectors by 27.5--55.7 percentage points in average ACC, with eight methods achieving at least 94.4\%. DDA and DoU reach 99.7\% and 99.3\%, respectively, while CNNSpot improves from 42.2\% to 97.9\%. Detector rankings also change: DDA, which achieves 49.7\% under GenImage training, surpasses UnivFD, the strongest method in the cross-domain setting. Together with the preceding transfer results, these gains demonstrate the value of HiTRI as a source of supervision for text-rich image detection. Performance nevertheless remains dependent on the detector and generation source: LOTA achieves 77.9\% on average and 57.2\% on Nano-Banana-2.1. HiTRI thus supports effective detector training within its covered distribution, while the following experiments examine transfer beyond the generators and image distributions represented during training.

\begin{table*}[t]
\centering
\caption{In-domain ACC (\%) across image generators. Subscripts indicate gains in percentage points over the corresponding cross-domain ACC values in Table~\ref{tab:generator_acc}.}
\label{tab:generator_acc_in_domain}
\begingroup

% 第一个参数为 ACC，第二个参数为增量
\newcommand{\accgain}[2]{#1\textsubscript{\scriptsize +#2}}

\setlength{\tabcolsep}{2pt}
\renewcommand{\arraystretch}{1.1}
\resizebox{\textwidth}{!}{%
\begin{tabular}{@{}l*{14}{c}|c@{}}
\toprule
Method
& Fibo2.0
& \shortstack{Flux-2-\\Klein-9B}
& \shortstack{Flux-3-\\Image-Klein}
& \shortstack{GLM-\\Image}
& \shortstack{GPT-\\Image-2.0}
& \shortstack{HiDream-\\O1-Image}
& \shortstack{Hunyuan-\\Image-3}
& \shortstack{Hunyuan-\\Image-2}
& \shortstack{MOSS-\\Image}
& \shortstack{Nano-\\Banano-2.1}
& \shortstack{Qwen-\\Image-2.1}
& \shortstack{Stable \\Diffusion 3.5}
& \shortstack{Z-Image-\\Turbo}
& \shortstack{krea-2-\\Turbo}
& Avg \\
\midrule
CNNSpot
& \accgain{\underline{97.5}}{46.7}
& \accgain{98.1}{57.2}
& \accgain{97.8}{58.5}
& \accgain{98.3}{45.3}
& \accgain{98.3}{63.9}
& \accgain{99.0}{51.4}
& \accgain{98.3}{62.1}
& \accgain{98.9}{54.9}
& \accgain{98.1}{62.4}
& \accgain{\underline{98.5}}{58.5}
& \accgain{97.9}{57.9}
& \accgain{93.5}{52.9}
& \accgain{97.9}{54.3}
& \accgain{98.5}{54.2}
& \accgain{97.9}{55.7} \\
UnivFD
& \accgain{95.7}{29.7}
& \accgain{95.0}{34.4}
& \accgain{96.4}{33.9}
& \accgain{95.8}{29.4}
& \accgain{96.7}{36.3}
& \accgain{95.6}{30.7}
& \accgain{95.6}{35.8}
& \accgain{96.1}{24.4}
& \accgain{94.3}{32.9}
& \accgain{92.8}{30.3}
& \accgain{95.3}{31.4}
& \accgain{90.3}{26.8}
& \accgain{93.6}{34.7}
& \accgain{93.2}{34.2}
& \accgain{94.7}{31.8} \\
NPR
& \accgain{93.2}{43.9}
& \accgain{96.1}{39.3}
& \accgain{94.4}{36.4}
& \accgain{95.4}{35.7}
& \accgain{95.1}{39.3}
& \accgain{95.4}{24.9}
& \accgain{94.4}{43.8}
& \accgain{95.0}{42.4}
& \accgain{93.9}{41.7}
& \accgain{95.4}{46.4}
& \accgain{95.0}{33.1}
& \accgain{91.1}{36.7}
& \accgain{92.5}{41.8}
& \accgain{94.3}{34.9}
& \accgain{94.4}{38.6} \\
DRCT
& \accgain{97.1}{61.1}
& \accgain{96.5}{57.2}
& \accgain{97.9}{58.5}
& \accgain{97.6}{38.5}
& \accgain{97.2}{57.4}
& \accgain{96.7}{34.3}
& \accgain{97.1}{51.5}
& \accgain{98.1}{22.1}
& \accgain{98.1}{53.8}
& \accgain{97.5}{43.8}
& \accgain{97.4}{56.0}
& \accgain{97.1}{26.7}
& \accgain{96.8}{53.5}
& \accgain{97.9}{47.8}
& \accgain{97.4}{47.3} \\
LOTA
& \accgain{74.4}{24.2}
& \accgain{85.0}{34.2}
& \accgain{81.3}{29.4}
& \accgain{77.1}{26.9}
& \accgain{76.4}{26.4}
& \accgain{81.0}{30.7}
& \accgain{83.2}{33.1}
& \accgain{75.7}{25.8}
& \accgain{82.1}{31.8}
& \accgain{57.2}{7.2}
& \accgain{84.0}{34.0}
& \accgain{69.7}{19.0}
& \accgain{84.4}{33.8}
& \accgain{78.6}{28.1}
& \accgain{77.9}{27.5} \\
DDA
& \accgain{\textbf{99.7}}{54.0}
& \accgain{\textbf{99.9}}{43.6}
& \accgain{\textbf{99.9}}{28.9}
& \accgain{\textbf{100.0}}{33.6}
& \accgain{\textbf{99.9}}{61.8}
& \accgain{\textbf{100.0}}{60.6}
& \accgain{\underline{99.4}}{55.1}
& \accgain{\textbf{99.9}}{54.2}
& \accgain{\textbf{99.9}}{53.5}
& \accgain{\textbf{99.4}}{48.2}
& \accgain{\textbf{100.0}}{49.3}
& \accgain{\underline{99.0}}{32.6}
& \accgain{\textbf{99.7}}{58.9}
& \accgain{\textbf{99.7}}{65.7}
& \accgain{\textbf{99.7}}{50.0} \\
$\mathrm{MF}^{2}\mathrm{DA}$
& \accgain{97.4}{42.6}
& \accgain{98.6}{46.4}
& \accgain{98.5}{46.9}
& \accgain{98.5}{38.9}
& \accgain{97.8}{46.5}
& \accgain{98.3}{40.8}
& \accgain{96.4}{40.6}
& \accgain{98.5}{33.8}
& \accgain{97.8}{48.1}
& \accgain{97.6}{44.0}
& \accgain{97.1}{38.2}
& \accgain{93.6}{33.2}
& \accgain{97.5}{48.3}
& \accgain{\underline{98.8}}{48.1}
& \accgain{97.6}{42.6} \\
DoU
& \accgain{\textbf{99.7}}{51.7}
& \accgain{\underline{99.0}}{38.9}
& \accgain{\underline{99.4}}{53.1}
& \accgain{\underline{98.9}}{25.3}
& \accgain{\underline{98.6}}{50.7}
& \accgain{\underline{99.3}}{24.7}
& \accgain{\textbf{100.0}}{40.7}
& \accgain{\underline{99.7}}{26.5}
& \accgain{\underline{99.3}}{39.2}
& \accgain{98.1}{53.1}
& \accgain{\underline{99.6}}{42.8}
& \accgain{\textbf{99.3}}{50.1}
& \accgain{\underline{99.3}}{34.2}
& \accgain{\textbf{99.7}}{21.5}
& \accgain{\underline{99.3}}{39.5} \\
IAPL
& \accgain{97.2}{67.5}
& \accgain{96.9}{66.1}
& \accgain{98.6}{70.3}
& \accgain{\underline{98.9}}{42.4}
& \accgain{98.3}{61.4}
& \accgain{98.9}{35.8}
& \accgain{98.9}{57.8}
& \accgain{98.3}{33.3}
& \accgain{98.6}{61.1}
& \accgain{96.9}{61.4}
& \accgain{98.1}{49.4}
& \accgain{96.5}{57.2}
& \accgain{98.3}{46.8}
& \accgain{97.6}{24.0}
& \accgain{98.0}{52.5} \\
\bottomrule
\end{tabular}%
}
\endgroup
\end{table*}

\subsubsection{Cross-Generator Generalization}
\label{sec:cross_generator_generalization}

We jointly train detectors on GPT-Image-2, FLUX.2-klein-9B, GLM-Image, and HunyuanImage-3.0, covering all six application categories. This subset combines contemporary proprietary and open-weight sources of text-rich synthesis while reserving FLUX-3-Image-Klein and HunyuanImage-2.1 to evaluate transfer between versions of represented series. The remaining eight generators form an unseen-series group. This design distinguishes performance on seen generators, unseen versions of seen series, and unseen series.

Table~\ref{tab:generator_acc_generalization} shows mean ACCs across the nine detectors of 95.1\%, 93.6\%, and 88.7\% for the three groups, respectively. Transfer between versions varies across detectors and series: DoU achieves similar ACC on FLUX.2 and FLUX-3 (97.9\% and 97.2\%), but obtains 98.2\% on HunyuanImage-3.0 and 80.6\% on HunyuanImage-2.1. Detection performance also varies substantially among unseen generators: Stable Diffusion 3.5 and Qwen-Image-2.1 yield mean ACCs of 78.2\% and 94.1\%, respectively. Even DDA, with the highest unseen-series average of 97.0\%, reaches only 81.4\% on Stable Diffusion 3.5, compared with 99.0\% under all-generator training. These results show that strong in-domain performance can coexist with substantial transfer failures. HiTRI's coverage of multiple generator series and versions enables these failures to be identified at a finer granularity than aggregate accuracy alone.

\begin{table*}[t]
\centering
\caption{Cross-generator ACC (\%) after joint training on GPT-Image-2, FLUX.2-klein-9B, GLM-Image, and HunyuanImage-3.0. Columns distinguish seen generators, unseen versions of seen series, and unseen series. Subscripts indicate signed changes in percentage points relative to the corresponding ACC values obtained by training on all 14 generators in Table~\ref{tab:generator_acc_in_domain}. Changes are calculated from the reported one-decimal reference values. Each Avg denotes the arithmetic mean within its group.}
\label{tab:generator_acc_generalization}
\begingroup

\newcommand{\accchange}[2]{#1\textsubscript{\scriptsize $#2$}}

\setlength{\tabcolsep}{2pt}
\renewcommand{\arraystretch}{1.1}
\resizebox{\textwidth}{!}{%
\begin{tabular}{@{}l*{5}{c}|*{3}{c}|*{9}{c}@{}}
\toprule
& \multicolumn{5}{c|}{Seen Generators}
& \multicolumn{3}{c|}{\shortstack{Unseen Versions\\of Seen Series}}
& \multicolumn{9}{c}{Unseen Series} \\
\cmidrule(lr){2-6}\cmidrule(lr){7-9}\cmidrule(lr){10-18}
Method
& \shortstack{GPT-\\Image-2.0}
& \shortstack{Flux-2-\\Klein-9B}
& \shortstack{GLM-\\Image}
& \shortstack{Hunyuan-\\Image-3.0}
& Avg
& \shortstack{Flux-3-\\Image-Klein}
& \shortstack{Hunyuan-\\Image-2.1}
& Avg
& Fibo2.0
& \shortstack{HiDream-\\O1-Image}
& \shortstack{MOSS-\\Image}
& \shortstack{Nano-\\Banano-2.1}
& \shortstack{Qwen-\\Image-2.1}
& \shortstack{Stable\\Diffusion 3.5}
& \shortstack{Z-Image-\\Turbo}
& \shortstack{Krea-2-\\Turbo}
& Avg \\
\midrule
CNNSpot
& \accchange{97.5}{-0.8} & \accchange{\underline{98.3}}{+0.2} & \accchange{98.5}{+0.2} & \accchange{97.4}{-0.9} & 97.9
& \accchange{96.9}{-0.9} & \accchange{\underline{97.8}}{-1.1} & 97.4
& \accchange{91.5}{-6.0} & \accchange{96.4}{-2.6} & \accchange{95.8}{-2.3} & \accchange{\underline{97.5}}{-1.0} & \accchange{93.5}{-4.4} & \accchange{76.3}{-17.3} & \accchange{96.3}{-1.7} & \accchange{\underline{97.5}}{-1.0} & 93.1 \\
UnivFD
& \accchange{93.6}{-3.1} & \accchange{93.3}{-1.7} & \accchange{93.9}{-1.9} & \accchange{92.9}{-2.7} & 93.4
& \accchange{93.2}{-3.2} & \accchange{93.6}{-2.5} & 93.4
& \accchange{93.2}{-2.5} & \accchange{92.4}{-3.2} & \accchange{92.1}{-2.2} & \accchange{90.7}{-2.1} & \accchange{92.4}{-2.9} & \accchange{\underline{87.1}}{-3.2} & \accchange{89.9}{-3.7} & \accchange{90.7}{-2.5} & 91.0 \\
NPR
& \accchange{97.2}{+2.1} & \accchange{97.4}{+1.3} & \accchange{97.6}{+2.2} & \accchange{96.0}{+1.6} & 97.0
& \accchange{97.2}{+2.8} & \accchange{95.6}{+0.6} & 96.4
& \accchange{\underline{95.6}}{+2.4} & \accchange{97.5}{+2.1} & \accchange{93.9}{-0.0} & \accchange{96.5}{+1.1} & \accchange{96.0}{+1.0} & \accchange{76.8}{-14.3} & \accchange{94.0}{+1.5} & \accchange{96.8}{+2.5} & 93.4 \\
DRCT
& \accchange{97.2}{-0.0} & \accchange{96.8}{+0.3} & \accchange{97.6}{-0.0} & \accchange{97.5}{+0.4} & 97.3
& \accchange{96.9}{-1.0} & \accchange{97.4}{-0.7} & 97.2
& \accchange{92.2}{-4.9} & \accchange{92.1}{-4.6} & \accchange{\underline{96.7}}{-1.4} & \accchange{96.1}{-1.4} & \accchange{96.9}{-0.5} & \accchange{\textbf{90.1}}{-7.0} & \accchange{92.2}{-4.6} & \accchange{95.1}{-2.8} & \underline{93.9} \\
LOTA
& \accchange{70.4}{-6.0} & \accchange{82.4}{-2.6} & \accchange{75.8}{-1.3} & \accchange{80.8}{-2.4} & 77.4
& \accchange{78.5}{-2.8} & \accchange{72.1}{-3.6} & 75.3
& \accchange{64.9}{-9.5} & \accchange{75.6}{-5.4} & \accchange{79.7}{-2.4} & \accchange{54.4}{-2.8} & \accchange{80.8}{-3.2} & \accchange{62.6}{-7.1} & \accchange{74.9}{-9.5} & \accchange{72.6}{-6.0} & 70.7 \\
DDA
& \accchange{\textbf{99.9}}{-0.0} & \accchange{\textbf{99.6}}{-0.3} & \accchange{\textbf{99.7}}{-0.3} & \accchange{\textbf{99.7}}{+0.3} & \textbf{99.7}
& \accchange{\textbf{99.9}}{-0.0} & \accchange{\textbf{99.0}}{-0.9} & \textbf{99.4}
& \accchange{\textbf{98.8}}{-1.0} & \accchange{\textbf{98.8}}{-1.3} & \accchange{\textbf{99.7}}{-0.2} & \accchange{\textbf{99.3}}{-0.1} & \accchange{\textbf{99.3}}{-0.7} & \accchange{81.4}{-17.6} & \accchange{\textbf{99.2}}{-0.5} & \accchange{\textbf{99.3}}{-0.4} & \textbf{97.0} \\
$\mathrm{MF}^{2}\mathrm{DA}$
& \accchange{97.6}{-0.2} & \accchange{97.6}{-1.0} & \accchange{97.8}{-0.7} & \accchange{96.3}{-0.2} & 97.3
& \accchange{97.2}{-1.3} & \accchange{\underline{97.8}}{-0.7} & \underline{97.5}
& \accchange{93.8}{-3.7} & \accchange{95.6}{-2.7} & \accchange{93.8}{-4.1} & \accchange{97.2}{-0.4} & \accchange{92.5}{-4.6} & \accchange{82.9}{-10.7} & \accchange{\underline{97.8}}{+0.3} & \accchange{97.4}{-1.4} & 93.9 \\
DoU
& \accchange{\underline{98.6}}{-0.0} & \accchange{97.9}{-1.1} & \accchange{97.4}{-1.5} & \accchange{\underline{98.2}}{-1.8} & \underline{98.0}
& \accchange{97.2}{-2.2} & \accchange{80.6}{-19.1} & 88.9
& \accchange{82.1}{-17.6} & \accchange{80.1}{-19.2} & \accchange{89.6}{-9.7} & \accchange{52.4}{-45.7} & \accchange{\underline{97.9}}{-1.7} & \accchange{73.9}{-25.4} & \accchange{65.0}{-34.3} & \accchange{65.0}{-34.7} & 75.7 \\
IAPL
& \accchange{97.8}{-0.5} & \accchange{96.8}{-0.1} & \accchange{\underline{98.6}}{-0.3} & \accchange{98.1}{-0.8} & 97.8
& \accchange{\underline{98.6}}{-0.0} & \accchange{95.0}{-3.3} & 96.8
& \accchange{91.8}{-5.4} & \accchange{\underline{98.3}}{-0.6} & \accchange{96.4}{-2.2} & \accchange{70.4}{-26.5} & \accchange{97.4}{-0.7} & \accchange{73.1}{-23.4} & \accchange{93.6}{-4.7} & \accchange{97.1}{-0.5} & 89.8 \\
\bottomrule
\end{tabular}%
}
\endgroup
\end{table*}

\subsubsection{Generalization to External Benchmarks}
\label{sec:external_generalization}

We evaluate detectors trained on the full HiTRI training split on nine external benchmarks (Table~\ref{tab:cross_dataset_generalization}). Generated images are taken from the corresponding benchmarks, and their accompanying real-image subsets are used when available. For benchmarks without an accompanying real-image subset, we use real images from ImageNet~\cite{cvpr/DengDSLL009}.

Performance varies substantially across methods and target benchmarks. For example, DoU achieves 96.1\% ACC on EvalGen but 52.5\% on GPT-Image-2-Twitter, while IAPL reaches 92.0\% on ARForensics but 45.9\% on Chameleon. These differences highlight the dependence of cross-dataset generalization on the target distribution. Transfer between HiTRI and GenImage is also asymmetric: all nine detectors achieve higher ACC in the HiTRI-to-GenImage direction than in the reverse direction (Table~\ref{tab:generator_acc}), indicating that transfer behavior depends on the combination of training and evaluation distributions.

TextRich provides a more targeted test of transfer to a closely related text-rich domain. Without retraining on TextRich, four HiTRI-trained detectors exceed 90\% ACC: DoU achieves 94.8\%, DRCT 92.3\%, DDA 91.7\%, and IAPL 90.6\%. These results demonstrate that several detectors trained on HiTRI retain strong performance on an external text-rich benchmark, providing evidence of cross-dataset transfer within this domain.

\begin{table*}[t]
\centering
\caption{Cross-dataset ACC (\%) of HiTRI-trained detectors on nine external benchmarks. Each benchmark score is averaged across all its subcategories. Benchmarks marked with $\clubsuit$ use real images from ImageNet because no accompanying real-image subset is available.}
\label{tab:cross_dataset_generalization}
\begingroup
\setlength{\tabcolsep}{4pt}
\renewcommand{\arraystretch}{1.1}
\resizebox{0.85\textwidth}{!}{%
\begin{tabular}{@{}l*{9}{l}}
\toprule
Method
& \rotatebox{18}{Chameleon}
& \rotatebox{18}{ARForensics}
& \rotatebox{18}{AIGIBench}
& \rotatebox{18}{EvalGen$\clubsuit$}
& \rotatebox{18}{ForenSynths}
& \rotatebox{18}{GenImage}
& \rotatebox{18}{\shortstack[l]{GPT-Image-2\\-Twitter$\clubsuit$}}
& \rotatebox{18}{\shortstack[l]{Qwen-Image\\-Bench$\clubsuit$}}
& \rotatebox{18}{TextRich} \\
\midrule
CNNSpot
& 63.9 & 52.0 & 59.4 & 56.8 & 53.9 & 52.0 & 61.5 & 56.3
& 71.9 \\
UnivFD
& \underline{77.5} & 65.6 & 66.9 & 87.4 & 60.2 & 66.2
& \textbf{78.5} & 81.1
& 66.4 \\
NPR
& 52.5 & 58.1 & 59.6 & 73.6 & 64.6 & 63.6 & 67.0 & 68.1
& 85.8 \\
DRCT
& \textbf{78.4} & \underline{80.9} & \underline{74.1} & 88.3
& \underline{79.6} & \underline{87.4} & 64.5 & 75.6
& \underline{92.3} \\
LOTA
& 36.4 & 66.3 & 56.6 & 46.4 & 61.7 & 64.7 & 39.7 & 53.6
& 84.0 \\
DDA
& 50.9 & 54.9 & 60.9 & 59.3 & 66.4 & 53.9 & 64.8 & 60.2
& 91.7 \\
$\mathrm{MF}^{2}\mathrm{DA}$
& 76.1 & 57.6 & 60.9 & 79.3 & 50.2 & 55.9
& \underline{71.4} & 77.0
& 73.7 \\
DoU
& 50.2 & 76.8 & 69.8 & \textbf{96.1} & 76.5 & 70.5
& 52.5 & \underline{82.2}
& \textbf{94.8} \\
IAPL
& 45.9 & \textbf{92.0} & \textbf{86.6} & \underline{91.9}
& \textbf{92.0} & \textbf{91.3} & 50.3 & \textbf{86.0}
& 90.6 \\
\bottomrule
\end{tabular}%
}
\endgroup
\end{table*}

\subsection{Robustness to Image Processing}
\label{sec:robustness_processing}

Beyond clean-image performance, evaluating detectors for practical high-stakes applications also requires examining their robustness to processing introduced during image dissemination. Payment records, credentials, and news graphics may undergo compression, resizing, and loss of detail when circulated online. To approximate these effects, we evaluate HiTRI-trained detectors on clean test images and their counterparts processed by JPEG compression, downsampling, and Gaussian blur, with blur providing a controlled test of sensitivity to reduced image detail.

\begin{figure*}[t]
\centering
\includegraphics[width=0.9\textwidth]{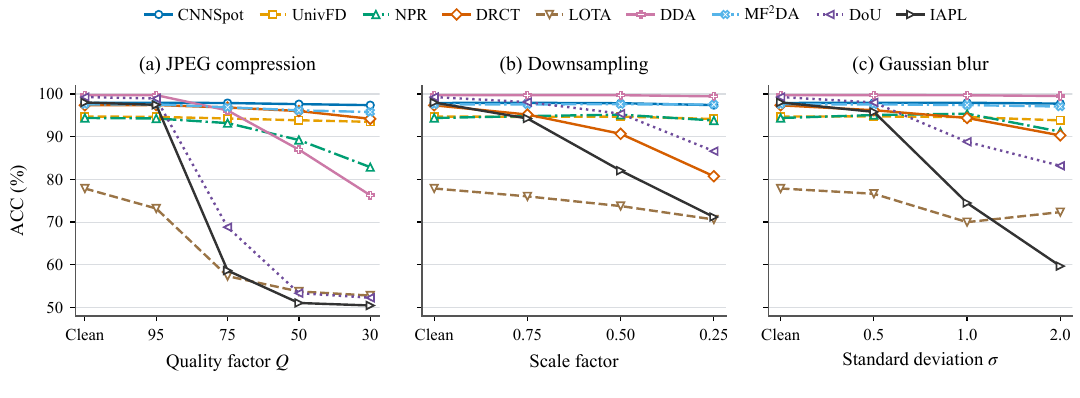}
\caption{Robustness of nine HiTRI-trained detectors to JPEG compression, downsampling, and Gaussian blur, measured by ACC (\%). Clean denotes evaluation without additional processing; processing severity increases from left to right in each panel.}
\label{fig:robustness_processing}
\end{figure*}

Figure~\ref{fig:robustness_processing} reveals substantial differences in robustness across detectors and processing operations. JPEG compression causes pronounced degradation in several methods: at $Q=30$, DoU and IAPL drop from clean ACCs of 99.3\% and 98.0\% to 52.3\% and 50.5\%, respectively. Sensitivity also differs across operations within the same detector. DDA retains 99.4\% ACC under downsampling at scale 0.25 and 99.5\% under Gaussian blur with $\sigma=2$, but falls to 76.3\% under JPEG compression at $Q=30$. In contrast, CNNSpot and $\mathrm{MF}^{2}\mathrm{DA}$ maintain ACC above 95\% across all tested conditions. These results show that high clean-image accuracy does not guarantee robustness to processing encountered during online dissemination. HiTRI therefore supports detector selection under different image-quality conditions and identifies processing-specific weaknesses relevant to high-stakes text-rich applications.

\subsection{Discussion and Future Directions}
\label{sec:benchmark_implications}

HiTRI provides a complementary basis for studying high-stakes text-rich image detection from three perspectives: data, methods, and evaluation. First, the benefits of target-domain training and the remaining cross-domain gaps highlight the importance of dataset coverage. Expanding generator, language, and application coverage, while better matching real and generated images by document type, layout, and acquisition conditions, would support more controlled studies of generalization. Second, prompt-derived references and verified text discrepancies support research on combining visual evidence with text recognition and field-level reasoning. These annotations provide auxiliary supervision and diagnostic references for MLLMs. Generated images without identified discrepancies in verified fields are particularly useful for investigating which detection cues remain informative as text rendering improves. Finally, evaluation should reflect the processing conditions and error costs of high-stakes applications. Future work can extend individual processing tests to sequences of compression, resizing, and recapture encountered during online dissemination. Evaluating false-positive rates and confidence calibration under these conditions would further support detector selection according to application-specific requirements.
\section{Conclusion}
\label{sec:conclusion}

To address the limited coverage of high-stakes text-rich imagery in existing AI-generated image detection benchmarks, we introduced HiTRI, containing 388k+ images across six application categories. Its application-oriented organization, prompt-derived text-fidelity annotations, and systematic evaluation protocols provide a unified resource for detector training, evaluation, and diagnostic analysis. Experiments demonstrate the value of target-domain training while identifying cross-domain generalization and robustness to image processing as key challenges in detecting generated text-rich images. HiTRI thus extends the scope of existing benchmarks, supports research on transferable and robust detection, and provides empirical evidence to inform detector selection for high-stakes text-rich applications.

\newpage
\section{LLM Usage Statement}

OpenAI GPT models were used selectively to assist with constructing and refining image-generation prompts, polishing the manuscript, and drafting limited portions of the experimental code. All AI-assisted content and code were reviewed and verified by the authors. The authors also verified the experimental results and take full responsibility for the final manuscript, code, and reported findings.
{
    \small
    \bibliographystyle{ieeenat_fullname}
    \bibliography{main}
}


\end{document}